\documentclass{article}

\PassOptionsToPackage{numbers,sort&compress}{natbib}
\usepackage[final]{neurips_2026}

\makeatletter
\renewcommand{\@noticestring}{RoboSynChallenge 2026}
\makeatother

\usepackage[T1]{fontenc}
\usepackage{amsmath,amssymb}
\usepackage{booktabs}
\usepackage{graphicx}
\usepackage[hidelinks]{hyperref}

\title{Time-Aligned Sim-Real Co-Training and Guarded Execution for Dual-Arm Manipulation}

\author{%
  Wenhao Li\textsuperscript{1,2} \quad Yurong Liu\textsuperscript{3} \quad Kai Kang\textsuperscript{4} \quad Yilong Yin\textsuperscript{1,\dag} \quad Liqiang Nie\textsuperscript{5,\dag} \\
  \textsuperscript{1}Shandong University \quad \textsuperscript{2}Shenzhen Loop Area Institute \\
  \textsuperscript{3}National University of Singapore \quad \textsuperscript{4}The Chinese University of Hong Kong, Shenzhen \\
  \textsuperscript{5}Harbin Institute of Technology (Shenzhen) \\
  \texttt{wenhao.li@mail.sdu.edu.cn}
}

\begin{document}

\maketitle

\begingroup
\renewcommand{\thefootnote}{\dag}
\footnotetext{Corresponding authors.}
\endgroup

\vspace{-11pt}
\begin{abstract}
We present PeaceVLA, our entry to the final phase of RoboSynChallenge 2026. It is a single multitask $\pi_{0.5}$ policy for the ten bimanual tasks, trained jointly on synthetic and real demonstrations, with three changes to the released baseline. First, we add 13,082 scripted expert episodes to the 10,000 released ones, with wider randomization that stays fixed within an episode. A randomization profile is accepted only if the experts keep their success rate on the official evaluation seeds. Second, the 600 real demonstrations are mapped onto the time base of the synthetic data, compressed twofold and sampled as often as synthetic data. Four training seeds are then averaged in weight space. Third, a guard layer resamples, blends and limits every action chunk and recovers from stalls. In the official preliminary evaluation, our preliminary model, trained on synthetic data alone, ranked 6th of 47 teams with 56.3\% success and a score of 48.8. With the organisers' code and seeds on an RTX 5090, this model reaches 66.4\% and the final model 68.4\% (684 of 1,000 episodes). Joint training also lowers the action error on withheld real demonstrations from 0.091 to 0.013\,rad. In the final evaluation on the physical robot, PeaceVLA succeeds in 54 of 200 trials (27.0\%) and ranks 8th of 19 finalists. It reaches the highest success of all teams on drawer open and place (85\%), while water pouring and item assembly remain unsolved. Code is available at \url{https://github.com/peacelwh/robosyn_team_submission}.
\end{abstract}

\section{Introduction}
\label{sec:intro}

RoboSynChallenge studies whether synthesized manipulation experience improves generalization when physical demonstrations are scarce \citep{robosynchallenge}. The benchmark comprises ten bimanual tasks on two AgileX Piper arms. For every task it provides 1,000 synthetic demonstrations generated with EmbodiChain \citep{embodichain} and 60 teleoperated demonstrations, and the final evaluation takes place on the physical robot. Vision-language-action (VLA) models \citep{rt2,openvla,octo,pi0,pi05}, pretrained on large collections of robot data \citep{oxe}, are the usual starting point for such tasks. Scripted experts in simulation complement them, because they supply successful trajectories at scale under controlled randomization \citep{mimicgen,robotwin,robotwinchallenge,dexscale,sim2realvla,graspvla}.

The final phase places three demands on a policy. The first is appearance. The real scenes contain new objects, as targets and as distractors, and the variation ranges follow the simulator but are not published. The second is time. Scripted experts are recorded at 25\,Hz and finish an episode in about 12\,s. Teleoperated demonstrations are recorded at 10\,Hz, the control rate of the robot, and their median duration is 25 to 58\,s depending on the task. The third is execution. Joint commands reach the arms unmodified, each trial is a single attempt of at most 1,000 steps, and a chunk of 50 actions \citep{act,diffusionpolicy} runs without visual feedback.

Neither data source is sufficient alone. In the organisers' study on the real robot \citep{robosynchallenge}, $\pi_{0.5}$ reaches 38.5\% success when trained on synthetic data and 33.0\% when trained on real data. Our preliminary model, which is trained on synthetic data alone, predicts withheld real demonstrations with a mean joint error of 0.091\,rad. This is four times the error of holding the current pose (0.023\,rad). Joint training on simulated and real data \citep{cotrain,cotrainwei} is the natural remedy, but a naive mixture leaves the two time scales inconsistent. Moreover, consecutive chunks that disagree at their boundary become abrupt commands on a lagging arm \citep{rtc}. We therefore ask whether real demonstrations can be added to a policy trained on synthetic data so that it fits the real robot without losing its simulated success.

Our entry, PeaceVLA, is a single multitask $\pi_{0.5}$ policy \citep{pi05} that answers each demand with one component. For appearance, we add 13,082 expert episodes with wider randomization to the 10,000 released ones. A randomization profile is accepted only if the scripted experts keep their success rate on the official evaluation seeds. For time, real demonstrations are mapped onto the 25\,Hz time base, compressed twofold and sampled as often as synthetic data. Four seeds are then averaged in weight space. For execution, a guard layer resamples each chunk to a speed chosen for the task, blends chunk boundaries, bounds the joint step and recovers from stalls. With these components, the error on withheld real demonstrations falls from 0.091 to 0.013\,rad without loss of simulated success. The guard layer costs no simulated success and lowers the peak command acceleration under simulated actuator lag by more than 40\%. On the robot, the policy succeeds in 54 of 200 trials and ranks 8th of 19 finalists. Sections~\ref{sec:method} to~\ref{sec:ablation} describe the method, the results and the ablations, and the appendix documents the evaluation on the robot.

\section{Training Data and Policy}
\label{sec:method}

\begin{figure}[t]
\centering
\includegraphics[width=\linewidth]{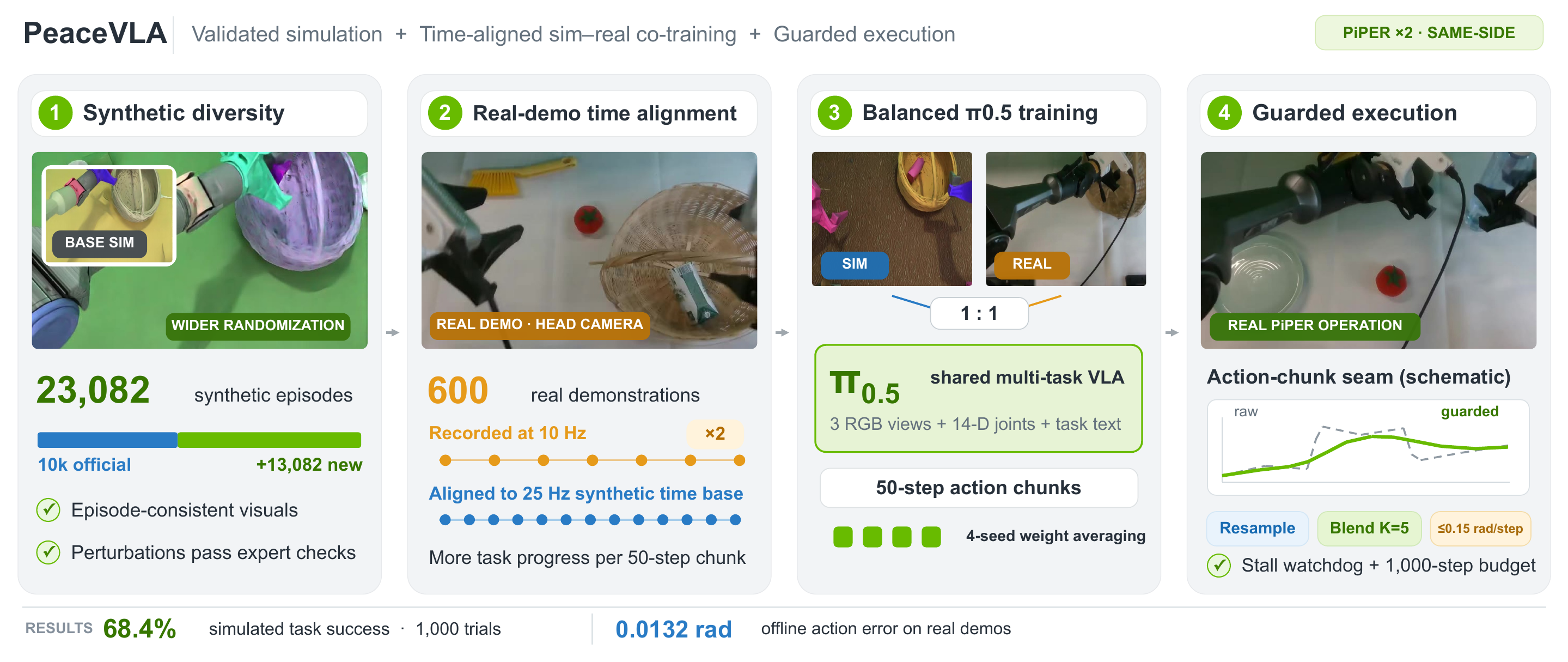}
\caption{Overview of PeaceVLA. (1) Released synthetic episodes are extended with our own under wider randomization. (2) Real demonstrations are mapped onto the 25\,Hz synthetic time base. (3) One $\pi_{0.5}$ policy is trained on both sources in equal shares, and four seeds are averaged. (4) A guard layer resamples, blends and limits every action chunk (the chart sketches Eq.~\ref{eq:seam}). All pictures are head camera frames from the synthetic and the released real data.}
\label{fig:pipeline}
\end{figure}

\paragraph{Data.} We train only on challenge data (Figure~\ref{fig:pipeline}, step 1). These are the released synthetic and real demonstrations and further synthetic episodes that we generate with the released scripted experts in EmbodiChain. No external data are used. The organisers release 1,000 expert episodes per task, recorded at 25\,Hz \citep{robosynchallenge}. They randomize lighting, object pose, material and size, table height and texture, background, camera parameters, initial robot pose and distractors. Domain randomization transfers only if it covers the test conditions \citep{domainrand}, and the ranges of the real evaluation are not published. We therefore collect five further sets with the same experts (Table~\ref{tab:data}). The first round contains three sets. They use the official configuration with new seeds, all ranges scaled by 1.3 (4,702 episodes), and the object and robot pose ranges scaled by 1.5 (2,360 episodes). The second round contains a set under a new randomization profile and 400 episodes of a revised expert for handle basket. Only successful episodes are stored, and no other filtering is applied. In total, the synthetic set holds 23,082 episodes (6.69 million frames) in LeRobot format \citep{lerobot}, and the real set holds 600 episodes (270,938 frames at 10\,Hz). The final model uses all of them. The ablation models train on 480 real episodes, and the rest are withheld.

\begin{table}[t]
\centering
\caption{Training episodes per task. The first column is the released synthetic set, and the next four are ours. ``Wider ranges'' combines the sets scaled by 1.3 and by 1.5, and ``Revised'' is the revised handle basket expert.}
\label{tab:data}
\small
\setlength{\tabcolsep}{4pt}
\begin{tabular}{@{}lrrrrrrr@{}}
\toprule
Task & Released & New seeds & Wider ranges & New profile & Revised & Synthetic & Real \\
\midrule
Table rearrangement & 1,000 & 0 & 740 & 500 & 0 & 2,240 & 60 \\
Click bell & 1,000 & 0 & 662 & 400 & 0 & 2,062 & 60 \\
Water pouring & 1,000 & 0 & 760 & 500 & 0 & 2,260 & 60 \\
Handle basket & 1,000 & 0 & 420 & 500 & 400 & 2,320 & 60 \\
Items handover & 1,000 & 0 & 1,080 & 400 & 0 & 2,480 & 60 \\
Drawer open and place & 1,000 & 120 & 940 & 400 & 0 & 2,460 & 60 \\
Mixer operating & 1,000 & 0 & 920 & 400 & 0 & 2,320 & 60 \\
Item assembly & 1,000 & 440 & 400 & 560 & 0 & 2,400 & 60 \\
Manipulate pipette & 1,000 & 200 & 880 & 400 & 0 & 2,480 & 60 \\
Sample loading & 1,000 & 320 & 260 & 480 & 0 & 2,060 & 60 \\
\midrule
Total & 10,000 & 1,080 & 7,062 & 4,540 & 400 & 23,082 & 600 \\
\bottomrule
\end{tabular}
\end{table}

The released configuration draws lighting and visual materials anew every ten steps, so a training episode flickers in a way that a real trial never does. Our profile draws them once per episode. It also widens the appearance space. Untextured surfaces take one of 256 colours with randomized metallic and roughness values. Rigid target objects are scaled along each axis by a factor between 0.8 and 1.2. The glass objects appear as opaque coloured or textured versions in half of the episodes. Up to two extra distractors from the other tasks are placed close to the target. No released range is narrowed.

A wider profile helps only if the task remains solvable. Before collecting data, we therefore run every scripted expert on the organisers' 100 evaluation seeds under both the official configuration and the new profile. Expert success changes by at most three episodes on nine tasks and rises from 75 to 96 on pipette manipulation. Changes that fail this test are dropped. For example, with distractors near the target the items handover expert succeeded in only 14 of 41 episodes, so this task keeps the original distractors. The handle basket expert was revised after the preliminary round (Section~\ref{sec:ablation}). After releasing the handle, it now holds for 12 steps, lifts by 8\,cm and only then retreats. The revised expert succeeds on 98 of the 100 official seeds.

\paragraph{Policy and training.} We train all parameters of $\pi_{0.5}$ \citep{pi05}, starting from the released base checkpoint, with the OpenPI JAX code. The model couples a PaliGemma backbone \citep{paligemma} with an action expert trained by flow matching \citep{flowmatching,pi0}. A single model serves the ten tasks. The language instruction selects the task, and the network has no task specific components. The observation consists of three RGB images of $480 \times 640$ pixels, from one head camera and two wrist cameras, and the joint state of dimension 14. Every image is resized with padding to $224 \times 224$ pixels. The model predicts a chunk of $H = 50$ actions in joint space, with arm joints as offsets from the measured state and grippers as absolute openings. Inference integrates the learned flow with ten Euler steps.

A position in the chunk should correspond to the same amount of task progress in both data sources (Figure~\ref{fig:pipeline}, step 2). The synthetic episodes define the time base, in which consecutive actions are $\Delta = 0.04$\,s apart. A real demonstration is a joint trajectory $\hat{a}(t)$ sampled at 10\,Hz, and its operator moves several times more slowly than a scripted expert. We interpolate $\hat{a}$ linearly and read the training chunk at a compressed rate,
\begin{equation}
a_k = \hat{a}(t + k s \Delta), \quad k = 1, \dots, H,
\label{eq:time}
\end{equation}
where $t$ is the observation time. With the compression factor $s = 2$, a chunk spans 4\,s of human motion instead of 2\,s. Each open loop segment therefore carries twice as much of the task.

\looseness=-1
Training proceeds in three stages under one cosine learning rate schedule (Figure~\ref{fig:pipeline}, step 3). The schedule is stretched to the new end step at each stage. The first stage runs 30k steps on synthetic data only. A branch with 10k further synthetic steps gives the preliminary model. The second stage runs 45k steps with 10\% real samples. The third runs 20k steps with 50\% real samples, time compression and the full synthetic set. Since real frames make up only 4\% of all frames, the third stage draws a real frame about 25 times as often as a synthetic one. We use AdamW \citep{adamw} with $\beta_1 = 0.9$, $\beta_2 = 0.95$, gradient clipping at 1.0 and 1,000 warmup steps. The learning rate decays from $2.5 \times 10^{-5}$ to $2.5 \times 10^{-6}$, and the weights follow an exponential moving average with decay 0.99. The batch size is 512 in the first stage and 256 afterwards. The third stage is run with four seeds, and the four parameter sets are averaged with uniform weights, which adds no inference cost \citep{swa}. The four runs start from the same second stage model, the condition under which such averages are known to work \citep{modelsoup}. We take the last step of every run, so no checkpoint is selected by its evaluation score.

\paragraph{Deployment.} At run time, the policy applies the same preprocessing as in training, queries the model once per chunk and executes all 50 actions open loop. A chunk covers 2\,s of simulated time. The weights are stored in bfloat16 and take 5.0\,GB. One policy call takes 92\,ms on an RTX 5090. This value is the median over 5,129 calls in the organisers' harness, without the first call that compiles the model.

On the real robot, a guard layer with four parts sits between the policy and the robot interface (Figure~\ref{fig:pipeline}, step 4). It needs only the observation and the commands already sent. \emph{Speed resampling} stretches the chunk linearly so that one control step of 0.1\,s advances $v$ model steps, where human pace corresponds to $v = 1.25$. We use $v = 1.25$ for item assembly, pipette manipulation, sample loading and water pouring, and $v = 1.5$ for the other six tasks. A chunk then lasts 4.0\,s or 3.3\,s. With these values, the longest real demonstration of any task would take 890 of the 1,000 allowed steps. \emph{Seam blending} smooths the jump of the arm joints at a chunk boundary. With $c$ the last command sent and $\delta = a_1 - c$ the jump, the first $K = 5$ actions of the new chunk are shifted,
\begin{equation}
a_i \leftarrow a_i - \Big(1 - \frac{i}{K + 1}\Big)\, \delta, \quad i = 1, \dots, K,
\label{eq:seam}
\end{equation}
which spreads the jump over $K + 1$ steps. Unlike real time chunking \citep{rtc}, this correction is applied after sampling and leaves the sampler unchanged. \emph{The step limit} bounds the change of every arm joint command by 0.15\,rad per step. This bound lies just above the largest step in the 600 human demonstrations (0.144\,rad), and commands are also clipped to the joint range. \emph{The stall watchdog} acts when the arm commands vary by less than 0.01\,rad over 50 steps. It then replays the last 40 commands backwards and queries the policy again, at most twice per episode.

\section{Evaluation and Results}
\label{sec:results}

\paragraph{Simulation protocol.} We report two evaluations in simulation and the final evaluation on the robot. In the \emph{official preliminary evaluation}, the organisers ran our preliminary model on their machine (RTX 5090). They used 100 fixed seeds per task, 1,000 episodes in total, under the setting \texttt{random} with expanded randomization and one environment per run. The score of a task is $75\,r + 20\,e + 5\,q$, where $r$ is the success rate, $e = 1 - n/L$ the action efficiency and $q$ the inference efficiency. Here $n$ is the mean number of executed steps and $L$ the step limit, and a failed episode counts as $L$ steps. The overall score is the mean over the ten tasks. In our \emph{own evaluation}, we run the organisers' evaluation code with the same seeds and settings on an RTX 5090. Unless stated otherwise, the policy runs at demonstration pace ($v = 1$) with the guard layer off. Models are compared on identical episodes with McNemar's test \citep{mcnemar}.

\begin{table}[t]
\centering
\caption{Results per task, with success in \%. The left and middle parts are simulation results on the organisers' 100 fixed seeds per task (setting \texttt{random}, RTX 5090). The left part is the official preliminary evaluation of our preliminary model. The middle part shows our own runs of the same protocol, and its three inner columns are means over three, three and four training seeds. $L$ is the step limit, and Steps counts failed episodes at $L$. The right part is the official final evaluation on the physical robot, with 20 trials per task and the rank among 19 finalists.}
\label{tab:results}
\small
\setlength{\tabcolsep}{2.7pt}
\begin{tabular}{@{}lrrrrrrrrrrr@{}}
\toprule
 & & \multicolumn{3}{c}{Official preliminary} & \multicolumn{5}{c}{Own evaluation, success} & \multicolumn{2}{c}{Final, robot} \\
\cmidrule(lr){3-5} \cmidrule(lr){6-10} \cmidrule(l){11-12}
Task & $L$ & Succ. & Steps & Score & Prelim. & + real & + data & + 95k & Final & Succ. & Rank \\
\midrule
Table rearrangement & 361 & 71 & 202.6 & 62.0 & 71 & 71.0 & 72.3 & 74.5 & \textbf{76} & 65 & 8 \\
Click bell & 361 & 94 & 69.8 & 86.6 & 88 & 84.7 & 86.0 & 87.3 & \textbf{89} & 35 & 13 \\
Water pouring & 500 & 84 & 234.7 & 73.6 & 85 & 84.0 & 94.3 & \textbf{95.0} & 94 & 0 & 13 \\
Handle basket & 500 & 11 & 481.0 & 9.0 & 90 & 81.3 & \textbf{95.0} & 94.3 & 94 & 45 & 8 \\
Items handover & 350 & 58 & 322.1 & 45.1 & \textbf{61} & 46.0 & 48.0 & 51.0 & 52 & 5 & 10 \\
Drawer open and place & 900 & 76 & 480.2 & 66.3 & 78 & 70.3 & 76.0 & 80.0 & \textbf{81} & 85 & 1 \\
Mixer operating & 500 & 83 & 293.8 & 70.5 & 89 & 82.3 & 88.0 & 89.5 & \textbf{94} & 10 & 9 \\
Item assembly & 500 & 26 & 440.4 & 21.9 & 32 & 22.7 & 30.7 & \textbf{33.5} & 33 & 0 & 3 \\
Manipulate pipette & 1,000 & 55 & 610.8 & 49.0 & 62 & 52.0 & 53.7 & 58.8 & \textbf{66} & 15 & 4 \\
Sample loading & 500 & 5 & 492.5 & 4.0 & 8 & 7.3 & \textbf{8.7} & 8.5 & 5 & 10 & 8 \\
\midrule
All tasks & & 56.3 & 362.8 & 48.8 & 66.4 & 60.2 & 65.3 & 67.2 & \textbf{68.4} & 27.0 & 8 \\
\bottomrule
\end{tabular}
\end{table}

\paragraph{Official preliminary result.} Our preliminary model obtained 56.3\% success and a score of 48.8 (Table~\ref{tab:results}, left), which placed it 6th of 47 teams. At 98\,ms per call, its inference efficiency term was 0. On our machine, the same model succeeds in 66.4\% of the same episodes. The two evaluations agree within seven episodes on nine tasks. They differ on handle basket, with 11 against 90 successes, and Section~\ref{sec:ablation} analyses this gap.

\paragraph{Final model.} The middle part of Table~\ref{tab:results} follows the model from the preliminary round to the final submission. Each column adds one change to its left neighbour. Adding real data in equal shares lowers simulated success from 66.4\% to 60.2\%. The likely reason is that half of the training samples now come from a domain that the simulator does not test. The synthetic data of the second round recover most of the loss (65.3\%). The largest gain occurs on handle basket (81.3 to 95.0), where the revised expert enters. Extending the schedule to 95k steps and averaging the four seeds add further gains. The final model succeeds in 684 of 1,000 episodes (68.4\%), although half of its training samples are real. Its margin of 2.0 points over the preliminary model lies within the sampling uncertainty of 1,000 episodes (95\% binomial half width of 2.9 points). We therefore claim no loss of simulated success, but not a significant gain. Eight tasks improve, by up to 9 points on water pouring, whereas items handover falls from 61 to 52 as soon as real data are added. Item assembly (33\%) and sample loading (5\%) remain hard. On these two tasks, the scripted experts themselves succeed on only 37 and 31 of the 100 seeds.

\paragraph{Final evaluation on the robot.} The organisers ran the final model on three physical platforms, with 20 trials per task spread over five scene settings (Appendix~\ref{app:robot}). Both efficiency terms were set to zero for all teams, so the score is $75\,r$. PeaceVLA succeeds in 54 of 200 trials (27.0\%), and its score of 20.25 ranks 8th of 19 finalists (Table~\ref{tab:results}, right). The best entry reaches 78.0\%. Drawer open and place reaches 85\%, the highest value of all teams. Simulated success does not predict success on the robot (Spearman $\rho = 0.22$ over the ten tasks). Water pouring and mixer operating fall from 94\% in simulation to 0\% and 10\%. Appendix~\ref{app:failures} analyses the failures from the evaluation logs and videos.

\section{Ablations and Failure Analysis}
\label{sec:ablation}

\begin{table}[t]
\centering
\caption{Synthetic versus mixed training, and the share of real samples in a batch. The mixed models use 480 real episodes and the synthetic data of the first round (18,142 episodes). Sim.\ success refers to the 1,000 episodes of our own evaluation. Real error is the mean absolute arm joint error of the predicted chunk on 60 withheld real demonstrations. Blank entries were not evaluated.}
\label{tab:ratio}
\small
\begin{tabular*}{\linewidth}{@{\extracolsep{\fill}}lrr@{}}
\toprule
Training data & Sim.\ success (\%) & Real error (rad) \\
\midrule
Hold current pose (no model) & & 0.0230 \\
Synthetic only (preliminary model) & \textbf{66.4} & 0.0914 \\
Mixed, 10\% real & & \textbf{0.0132} \\
Mixed, 50\% real, time compression & 63.8 & \textbf{0.0132} \\
Mixed, 75\% real, time compression & 58.6 & \textbf{0.0132} \\
\bottomrule
\end{tabular*}
\end{table}

\paragraph{Synthetic versus mixed training.} Table~\ref{tab:ratio} varies the share of real samples. To measure the fit to the real robot, we query the policy at every 15th frame of 60 withheld real demonstrations, as at run time. We then compare the predicted chunk with the next second of recorded actions. Without real data the policy does not fit the real robot. Its error of 0.0914\,rad (5.2$^\circ$) is four times that of holding the current pose. Joint training reduces the error to 0.0132\,rad (0.76$^\circ$), and this value does not change between 10\% and 75\% real samples. The ratio matters in simulation instead. Raising the share from 50\% to 75\% costs 5.2 points, mainly on drawer, mixer and pipette (18, 10 and 10 points). With all 600 real episodes, the same comparison gives 60.2\% against 56.8\%. We therefore use 50\%.

\paragraph{Time compression.} We next test whether compression harms this fit. Read at the compressed rate, the chunks of the second stage model, which was trained without compression, have an error of 0.0150\,rad. With compression the error converges to 0.0132\,rad. Compression therefore costs no accuracy, while it halves the number of chunk boundaries per trial.

\paragraph{Data, schedule and weight averaging.} The three seeds trained with the 4,940 episodes of the second round win 51 more episodes on average than the three seeds trained without them. This is the step from 60.2\% to 65.3\% in Table~\ref{tab:results}, and the paired comparisons are significant (McNemar $p$ between 0.0001 and 0.006). Extending the final stage from 85k to 95k total steps raises the seed mean from 652.7 to 672.2 successes, but no single paired gain is significant ($p$ between 0.10 and 0.33). The average of the four seeds scores 684 and exceeds each of its members (668 to 675), again within noise ($p \geq 0.29$). An average of two earlier models scored 656, below both of its parents. We therefore regard averaging as an inexpensive way to reduce seed variance and not as a guaranteed gain.

\paragraph{Guards and execution speed.} The guard layer could not be tested on the robot before the final evaluation, so we check it in three ways in advance. First, we replay the 600 real demonstrations through it. The guard changes one command in total and never triggers the watchdog. Second, we simulate actuator lag on the same demonstrations by letting the arm follow its commands with a delay of three frames. Seam blending then lowers the peak arm acceleration from 0.25 to 0.14\,rad/step$^2$. Under a velocity cap of 0.5\,rad/s, the step limit reduces the largest command step from 0.64 to 0.15\,rad. Third, 22 paired task runs in simulation with guards off and on yield 1,294 successes each in 2,200 episodes. The guard layer is thus neutral for simulated success. Faster execution earns efficiency points but can cost success. On handle basket, 40 episodes at 1.0, 1.2, 1.25 and 1.5 times the demonstration pace give 39, 37, 35 and 24 successes. The six tasks that we run at $v = 1.5$ move at 1.2 times human pace, and the matching setting in simulation gives 188 of 220 successes, against 192 at demonstration pace. We therefore do not go beyond $v = 1.5$.

\paragraph{Failure modes in simulation.} All failures of the official preliminary evaluation are timeouts, and three tasks account for most of them. On handle basket, the open left gripper catches the basket handle while retreating and tips the basket over in 85 of the 89 failures. On our machine the same scenes are reproduced exactly, and the logged actions succeed when replayed open loop. The contact outcome therefore differs between machines. We changed the demonstrations and not the policy, using the revised expert of Section~\ref{sec:method}. This change raised the success on our machine from 81.3\% to 95.0\%. On item assembly, 37 of the 74 failures end within 4\,cm and 15$^\circ$ of the goal pose, and 30 end far from it and misaligned. After 330 to 370 steps the policy opens both grippers, because the training episodes last about 270 steps and contain no later samples. On sample loading, the policy succeeds in 5\% of the trials and the scripted expert in 31\%. Appendix~\ref{app:failures} reports the failure modes on the robot.

\section{Conclusion}
\label{sec:conclusion}

PeaceVLA adds real demonstrations to a VLA policy trained on synthetic data without losing simulated success. It rests on a common time base for the two data sources, on synthetic data that are widened only under a check with the scripted experts, and on weight averaging over seeds. A guard layer then bounds every command at run time. Joint training reduces the action error on withheld real demonstrations sevenfold, from 0.091 to 0.013\,rad. It initially costs 6.2 points of simulated success, of which the second round of synthetic data recovers 5.1. The guard layer leaves simulated success unchanged and reduces the peak acceleration under simulated actuator lag from 0.25 to 0.14\,rad/step$^2$. On the physical robot the policy reaches 27.0\% success and rank 8 of 19, with the best result of all teams on one task and no success on two. The logged commands stay within the bounds of the guard layer, but on several tasks the arms stall before or after the first subtask. Simulated success was thus a weak predictor of success on the robot, and closing this gap remains open.

\clearpage
\bibliographystyle{plainnat}
\bibliography{references}

\clearpage
\appendix
\section{Final Evaluation on the Physical Robot}
\label{app:robot}

This appendix was added after the final evaluation. The method, the model and the six pages of the main text describe the system as it was submitted. Only the results on the robot are new.

\paragraph{Protocol.} The organisers ran the final round on three robot platforms. Each platform has two AgileX Piper arms, one head camera and two wrist cameras (Figure~\ref{fig:app_views}). Every finalist was evaluated on the ten tasks with 20 trials per task. The 20 trials cover five scene settings with four trials each. The organisers name the settings base, distractors, highlight, blue cloth and patterned cloth (Figure~\ref{fig:app_scenes}). In 15 of our trials an object was also replaced by a variant, namely another bell, drawer, pen, plate or cup. A trial ends at success, after 1,000 commands, after 600\,s, or when the operator stops it. The organisers set both efficiency terms to zero for all teams, so the final score is $75\,r$ with the success rate $r$.

\paragraph{Sources.} All numbers in the appendix come from two sources. The first is the final leaderboard published by the organisers, in its state of 7 December 2026 with 19 finalists. The second is the evidence that the organisers released to us for our 200 trials. For every trial it holds a signed manifest with task, platform, setting, seed and outcome. It also holds a log of every command and of the joint state measured after it, timing records of every policy call, and the videos of the three cameras. We verified every file against the checksums of the manifest. Our count of 54 successes from the manifests agrees with the leaderboard on all ten tasks. The frames in the figures are taken from the head camera videos.

\begin{table}[htb]
\centering
\caption{Official final evaluation on the physical robot, 20 trials per task. Sim.\ is the success of the final model in simulation (Table~\ref{tab:results}). Rank, Best and Median refer to the 19 finalists, and teams with equal success share a rank. The five columns on the right count our successes among the four trials of each scene setting.}
\label{tab:robot}
\small
\setlength{\tabcolsep}{3.6pt}
\begin{tabular}{@{}lcrrrrrrrrrr@{}}
\toprule
 & & \multicolumn{2}{c}{Success (\%)} & \multicolumn{3}{c}{Finalists} & \multicolumn{5}{c}{Successes of 4 trials per setting} \\
\cmidrule(lr){3-4} \cmidrule(lr){5-7} \cmidrule(l){8-12}
Task & Platform & Sim. & Robot & Rank & Best & Median & Base & Distr. & Highl. & Blue & Patt. \\
\midrule
Table rearrangement & 1 & 76 & 65 & 8 & 100 & 55 & 3 & 1 & 4 & 3 & 2 \\
Click bell & 1 & 89 & 35 & 13 & 100 & 55 & 1 & 0 & 2 & 2 & 2 \\
Water pouring & 1 & 94 & 0 & 13 & 75 & 10 & 0 & 0 & 0 & 0 & 0 \\
Handle basket & 2 & 94 & 45 & 8 & 100 & 35 & 2 & 2 & 2 & 2 & 1 \\
Items handover & 3 & 52 & 5 & 10 & 100 & 5 & 0 & 0 & 0 & 1 & 0 \\
Drawer open and place & 1 & 81 & \textbf{85} & \textbf{1} & 85 & 5 & 4 & 2 & 3 & 4 & 4 \\
Mixer operating & 3 and 2 & 94 & 10 & 9 & 75 & 10 & 0 & 0 & 0 & 1 & 1 \\
Item assembly & 3 & 33 & 0 & 3 & 30 & 0 & 0 & 0 & 0 & 0 & 0 \\
Manipulate pipette & 1 & 66 & 15 & 4 & 75 & 0 & 2 & 0 & 1 & 0 & 0 \\
Sample loading & 2 & 5 & 10 & 8 & 75 & 5 & 0 & 0 & 1 & 0 & 1 \\
\midrule
All tasks & & 68.4 & 27.0 & 8 & 78.0 & 25.0 & 12 & 5 & 13 & 13 & 11 \\
\bottomrule
\end{tabular}
\end{table}

\paragraph{Result.} PeaceVLA succeeds in 54 of 200 trials (Table~\ref{tab:robot}). This success rate of 27.0\% gives a score of 20.25 and rank 8 of 19, for which the entry received a third prize. The success rates of the finalists range from 0 to 78.0\% with a median of 25.0\%. Our best task is drawer open and place with 17 of 20 trials. This is the highest value of all teams on this task, on which the median finalist reaches 5\%. Table rearrangement follows with 13 successes, handle basket with 9 and click bell with 7. The other six tasks have at most three successes each, and water pouring and item assembly have none. Item assembly was hard for every team. Only two finalists have any success on it, and the best reaches 30\%.

\paragraph{Execution and the time limit.} During the evaluation the organisers reported that one of our water pouring trials had reached the limit of 600\,s after 958 commands. At that time every command was a separate exchange between the policy and the robot. We registered a correction that leaves the commands unchanged. It adds a clock that reports where the time of a trial goes, and a budget of 540\,s after which the policy ends the trial itself and reports a failure. The organisers then executed our policy through an interface that sends a whole chunk of 33 or 40 commands in one call, while the joint state is still measured after every command. The guard layer needs only the commands already sent and the measured state, so it runs unchanged in this mode. All 200 scored trials were executed in this way.

\begin{table}[htb]
\centering
\caption{Timing of our 200 trials by platform. The time per command includes policy calls and transport. Longest is the longest trial, and the last column counts the trials that the policy ended through its budget of 540\,s.}
\label{tab:timing}
\small
\setlength{\tabcolsep}{5pt}
\begin{tabular}{@{}lrrrrrr@{}}
\toprule
 & & \multicolumn{2}{c}{Median time (s)} & \multicolumn{2}{c}{Duration (s)} & \\
\cmidrule(lr){3-4} \cmidrule(lr){5-6}
Platform & Trials & between commands & per command & 1,000 commands & Longest & Ended by budget \\
\midrule
1 & 100 & 0.134 & 0.22 & 213 & 491 & 1 \\
2 & 44 & 0.138 & 0.32 & 212 & 459 & 0 \\
3 & 56 & 0.145 & 0.40 & 341 & 583 & 9 \\
\bottomrule
\end{tabular}
\end{table}

\begin{figure}[htb]
\centering
\includegraphics[width=\linewidth]{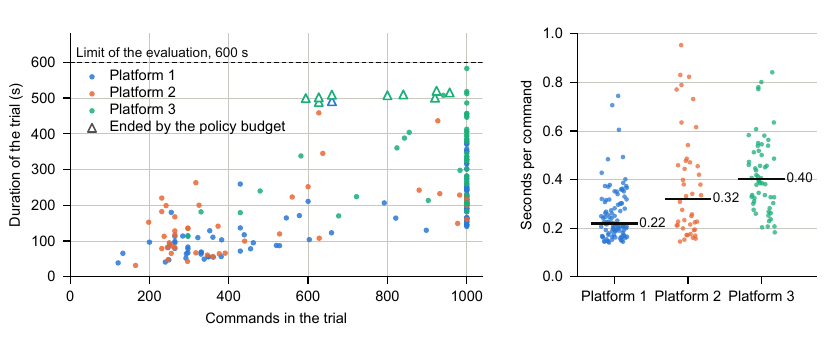}
\caption{Timing of the 200 trials. Left, duration against the number of commands. No trial reaches the limit of 600\,s, and the triangles mark the 10 trials that the policy ended through its budget. Right, time per command including policy calls and transport. Each dot is one trial and the bar is the median.}
\label{fig:app_timing}
\end{figure}

Table~\ref{tab:timing} and Figure~\ref{fig:app_timing} summarise the timing. We measure the duration of a trial from its first command to the last measured state. Consecutive commands are 0.134 to 0.145\,s apart, which is somewhat slower than the nominal control period of 0.1\,s. A trial of 1,000 commands takes about 213\,s on platforms 1 and 2 and 341\,s on platform 3 (medians). The policy call itself takes 0.143\,s per chunk on the organisers' server (median over the 130 trials with this record). On platform 3, most of the time goes into the exchange of the measured feedback. No trial reaches 600\,s by this measure, and the longest lasts 583\,s. In 10 trials, 9 of them on platform 3, the log records that the policy ended the trial through its budget. These trials stop after 489 to 520\,s and 594 to 957 commands, and all of them count as failures. Two further trials ended for technical reasons that the logs record. One table rearrangement trial stopped after 132 commands because the right arm was disabled, and one item assembly trial stopped when the feedback connection failed. Both count as failures as well.

\begin{figure}[htb]
\centering
\includegraphics[width=\linewidth]{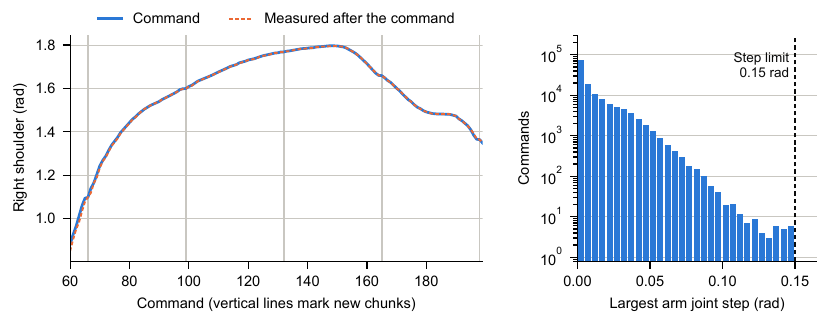}
\caption{Commands on the robot. Left, commanded and measured angle of one joint in a successful drawer trial. The two curves coincide, and the chunk boundaries leave no visible jump. Right, largest arm joint step of all 141,713 pairs of consecutive commands on a logarithmic scale. No step exceeds the limit of 0.15\,rad.}
\label{fig:app_tracking}
\end{figure}

\paragraph{Commands on the robot.} The logs contain 141,913 commands in 4,061 chunks. They allow us to check the guard layer of Section~\ref{sec:method} on the robot (Figure~\ref{fig:app_tracking}). The largest change of an arm joint between two consecutive commands is 0.150\,rad. This is the step limit, and it is reached in two trials. Only 93 commands change a joint by more than 0.1\,rad. At the boundary between two chunks the command jumps by 0.0008\,rad in the median and by at most 0.019\,rad. The joint state measured after a command differs from this command by 0.0013\,rad on average in the median trial, and by at most 0.0027\,rad in any trial. The arms thus follow the commands closely, and the commands stay within the bounds that the guard layer was designed to enforce. The failures analysed in Appendix~\ref{app:failures} are therefore failures of the predicted actions and not of their execution.

\clearpage
\section{Failure Analysis on the Robot}
\label{app:failures}

Of our 146 failed trials, 90 run to the limit of 1,000 commands, 42 are stopped by the operator, 10 are ended by the time budget of the policy and 4 end for technical or unrecorded reasons. The 54 successes take 330 commands and 104\,s in the median. We analyse the failures with the command logs and the head camera videos. The logs give counts, and the videos show what happened. Statements about causes are hypotheses, since we could not run experiments on the robot.

\begin{figure}[t]
\centering
\includegraphics[width=\linewidth]{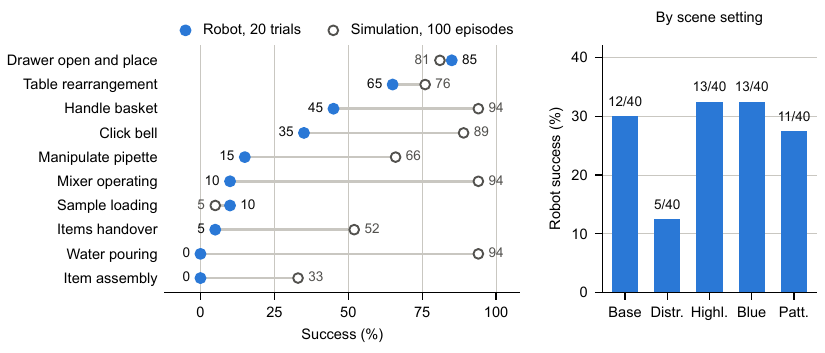}
\caption{Left, success of the final model per task in simulation and on the robot. Right, success on the robot by scene setting, with 40 trials per setting.}
\label{fig:app_simreal}
\end{figure}

\paragraph{Simulation versus robot.} Figure~\ref{fig:app_simreal} compares the two evaluations of the final model. Two tasks keep their level. Drawer open and place has 81\% in simulation and 85\% on the robot, and table rearrangement has 76\% and 65\%. Sample loading is low in both. The other seven tasks lose between 33 and 94 points. Water pouring falls from 94\% to 0\%, mixer operating from 94\% to 10\%, click bell from 89\% to 35\% and handle basket from 94\% to 45\%. The rank correlation between the two columns is 0.22. For our model, success on the released simulation seeds is therefore not a usable predictor of success on the robot. This also qualifies the model selection of Section~\ref{sec:ablation}, which compared training variants by simulated success.

\paragraph{Scene settings and variants.} The scenes with distractor objects yield 5 successes in 40 trials. The other four settings yield 11 to 13 each (Figure~\ref{fig:app_simreal}, right). If the 54 successes were spread at random over the 200 trials, a group of 40 would contain 5 or fewer with a probability of 0.014. Distractors thus hurt the policy, although the wider randomization profile of Section~\ref{sec:method} adds distractors in simulation. Changed lighting and changed cloths have no visible effect. The 15 trials with a variant object have 7 successes. The 85 other trials of the same five tasks have 31. A different bell, drawer, pen, plate or cup therefore did not lower success.

\begin{figure}[t]
\centering
\includegraphics[width=\linewidth]{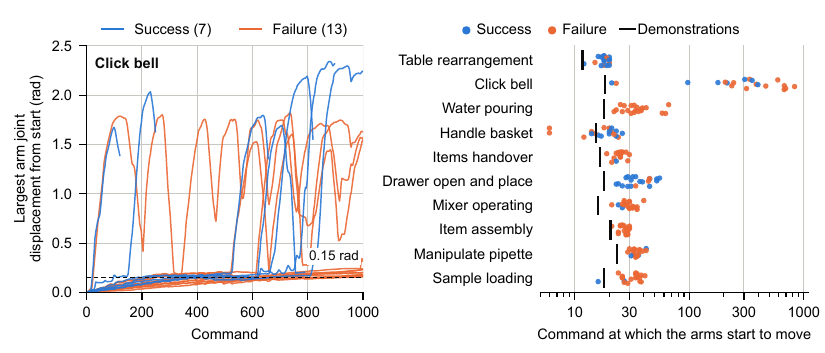}
\caption{Start of the motion on the robot. Left, largest displacement of an arm joint command from the start in the 20 click bell trials. Nine failed trials never leave the band below 0.3\,rad. Right, command at which the arms start to move in all 200 trials, on a logarithmic axis. The black bars mark the median start of the released demonstrations at our execution speed.}
\label{fig:app_hesitation}
\end{figure}

\paragraph{Hesitation at the start.} Figure~\ref{fig:app_hesitation} shows the most distinct failure. We say that the arms have started to move once an arm joint command is more than 0.15\,rad away from its first value. On nine tasks this happens after 18 to 34 commands (median per task). The released demonstrations start after 1.4 to 2.4\,s, which corresponds to 12 to 24 commands at our execution speed. The policy thus starts as the operators did. Click bell is the exception, with a median of 326 commands. In 9 of its 13 failed trials no arm joint moves more than 0.3\,rad from the start within 1,000 commands, and the gripper commands stay constant. The arm does not stand still. It drifts slowly, and in 10 of the 13 failed trials no window of 50 commands is constant enough to trigger the stall watchdog. Once the arm does leave the start pose, the bell is usually pressed. The seven successes need 121 to 1,000 commands, where the same task takes 70 steps on average in the simulation of the preliminary round. The failure thus lies in starting the motion and not in the motion itself. A possible cause is that every demonstration begins with a pause in which the arms are still. When the scene does not match the training images, the policy may keep predicting this first phase. We did not test this explanation.

\begin{figure}[p]
\centering
\includegraphics[width=\linewidth]{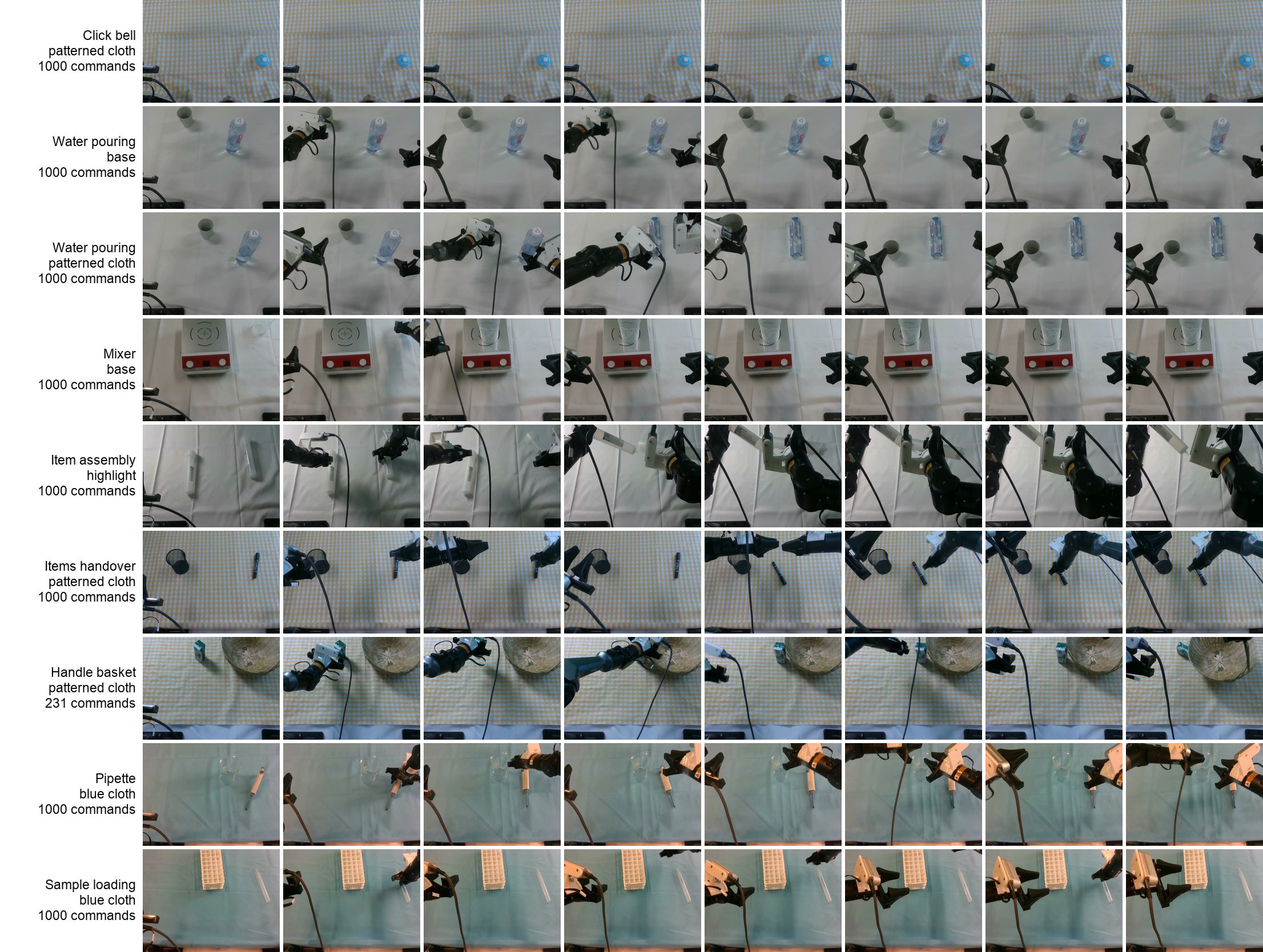}
\caption{Failed trials on the robot, eight head camera frames per trial spread evenly over the trial. Click bell, the arm never enters the scene. Water pouring, the left arm halts near the cup (first row) or the bottle is knocked over (second row). Mixer, the beaker stands on the mixer but the switch is not flipped. Item assembly, both tubes are held but not docked. Items handover, the pen is not transferred. Handle basket, the trial is stopped by the operator after the lift fails. Pipette and sample loading, the grasped object is not brought to its target.}
\label{fig:app_failures}
\end{figure}

\paragraph{Stalls after partial progress.} On other tasks the arms start in time and then stop (Figure~\ref{fig:app_failures}). On water pouring, both grippers open in all 20 trials, and the mean arm speed then stays below 0.002\,rad per command for 53\% of the trial. In the videos the left arm halts near the cup and usually does not grasp it. The stall watchdog did act. The logs show at least one backward replay in 16 of the 20 water pouring trials and in 10 of the 20 mixer trials. These recoveries did not resolve the stalls, because the policy stopped again at the same point. On mixer operating, the first arm places the beaker on the mixer in most trials, but the second arm does not flip the switch. On item assembly, both arms pick up their tube and bring the tubes together, but the docking never completes. This agrees with the simulated failures of Section~\ref{sec:ablation}, where half of the failed episodes end close to the goal pose. On handle basket, the item is placed in the basket in almost every trial. The failures occur when the second arm lifts the basket, and the operator stopped all 11 failed trials early. On items handover, the arms reach for the pen but rarely complete the grasp and the transfer. In most of these cases the first subtask is the reliable part and the transition to the next one fails.

\paragraph{Appearance.} Figure~\ref{fig:app_scenes} shows that the scenes on the robot differ from the synthetic ones in ways that our randomization does not cover. The robot scenes use a white cloth and real household and laboratory objects. In four tasks the scene contains a transparent bottle, beaker or test tube, namely water pouring, mixer operating, pipette manipulation and sample loading. These four tasks have 7 successes in 80 trials. The other six tasks have 47 in 120. The simulator renders glass objects as well, and our profile replaces them by opaque versions in half of the episodes. Their appearance on the robot nevertheless differs clearly from the rendered one. The 600 real demonstrations show real objects of this kind, but with 60 episodes per task they did not make the policy reliable on them.

\paragraph{What we would change.} Three changes follow from this analysis, and none of them has been tested. First, the stall watchdog should react to slow drift and to a missing start, since its criterion of constant commands missed the hesitation on click bell. Second, the pause at the beginning of the demonstrations should be removed or marked during training, so that the first chunk always contains motion. Third, model selection needs a signal that is closer to the robot than the released simulation seeds. Candidates are simulated scenes with transparent objects and withheld cloths, and closed loop replay on withheld real demonstrations.

\clearpage
\section{Qualitative Results on the Robot and in Simulation}
\label{app:gallery}

\begin{figure}[p]
\centering
\includegraphics[width=\linewidth]{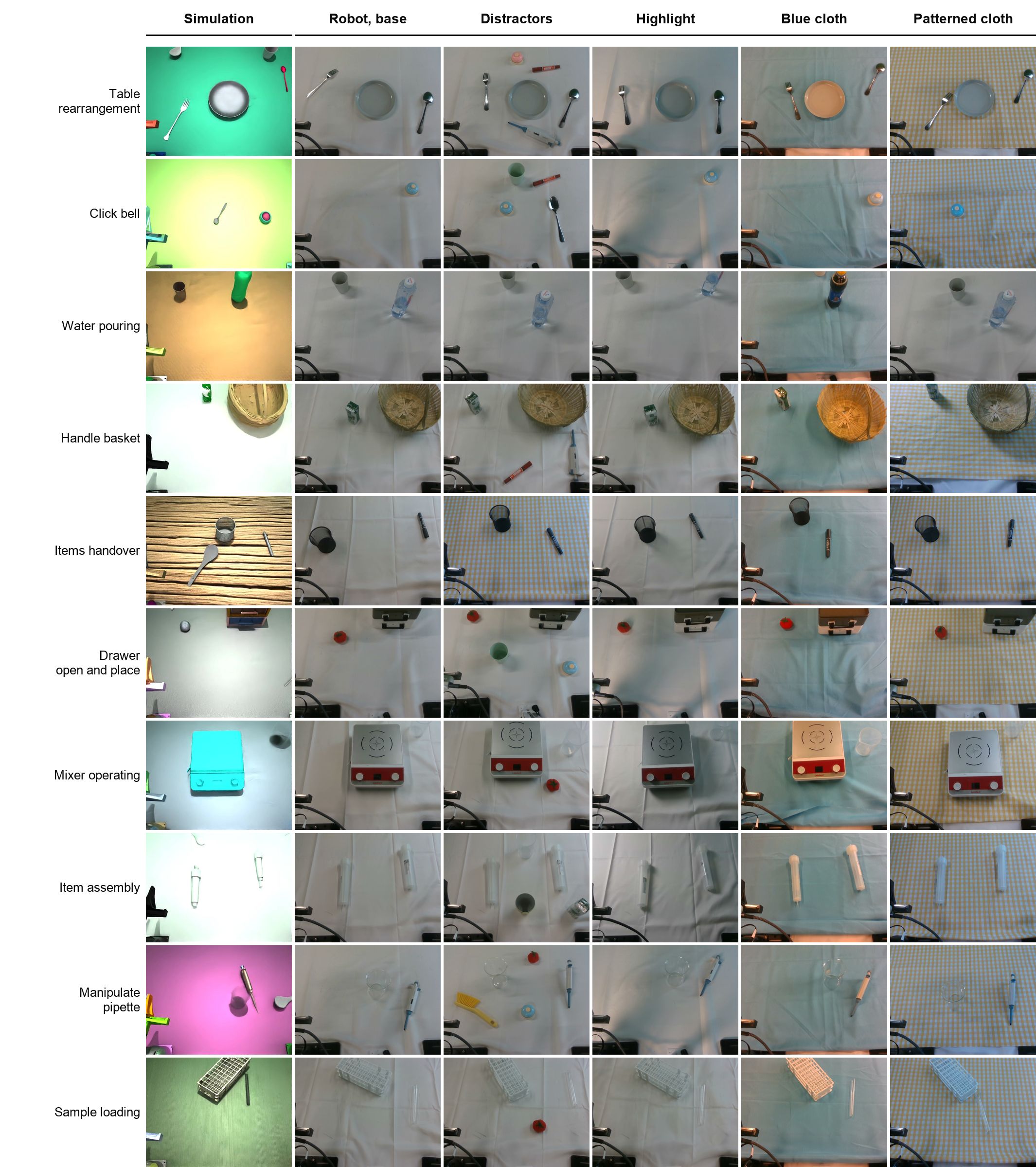}
\caption{Scenes of the ten tasks from the head camera. The first column shows an episode of the released synthetic data. The other columns show the first frame of one of our trials on the robot in each of the five scene settings. The robot scenes use a white, blue or patterned cloth and real objects, including transparent glassware that looks different from the rendered glass.}
\label{fig:app_scenes}
\end{figure}

\begin{figure}[p]
\centering
\includegraphics[width=0.86\linewidth]{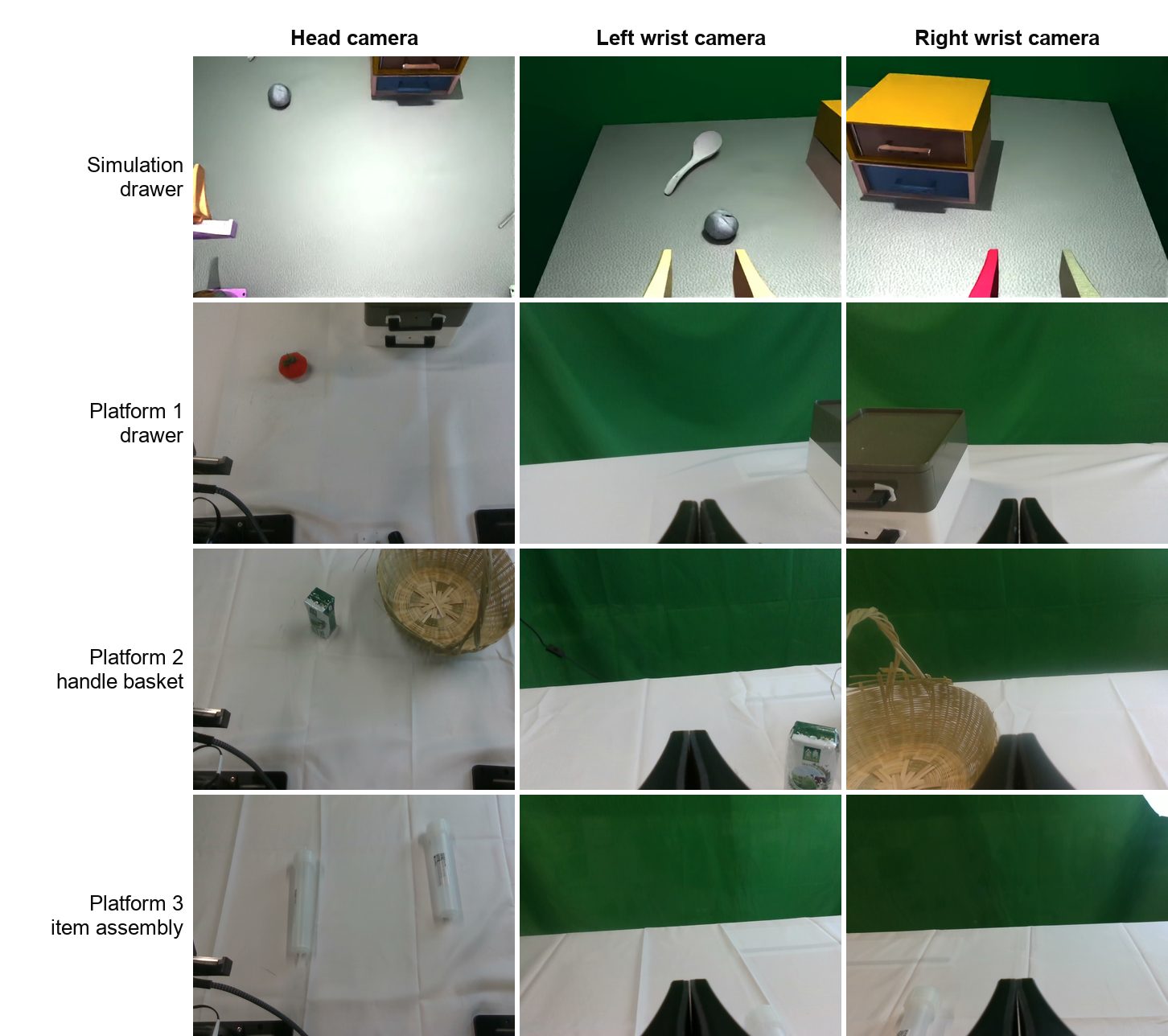}
\caption{The three camera views that the policy receives, in simulation and on the three robot platforms at the start of a trial.}
\label{fig:app_views}
\end{figure}

\begin{figure}[p]
\centering
\includegraphics[width=\linewidth]{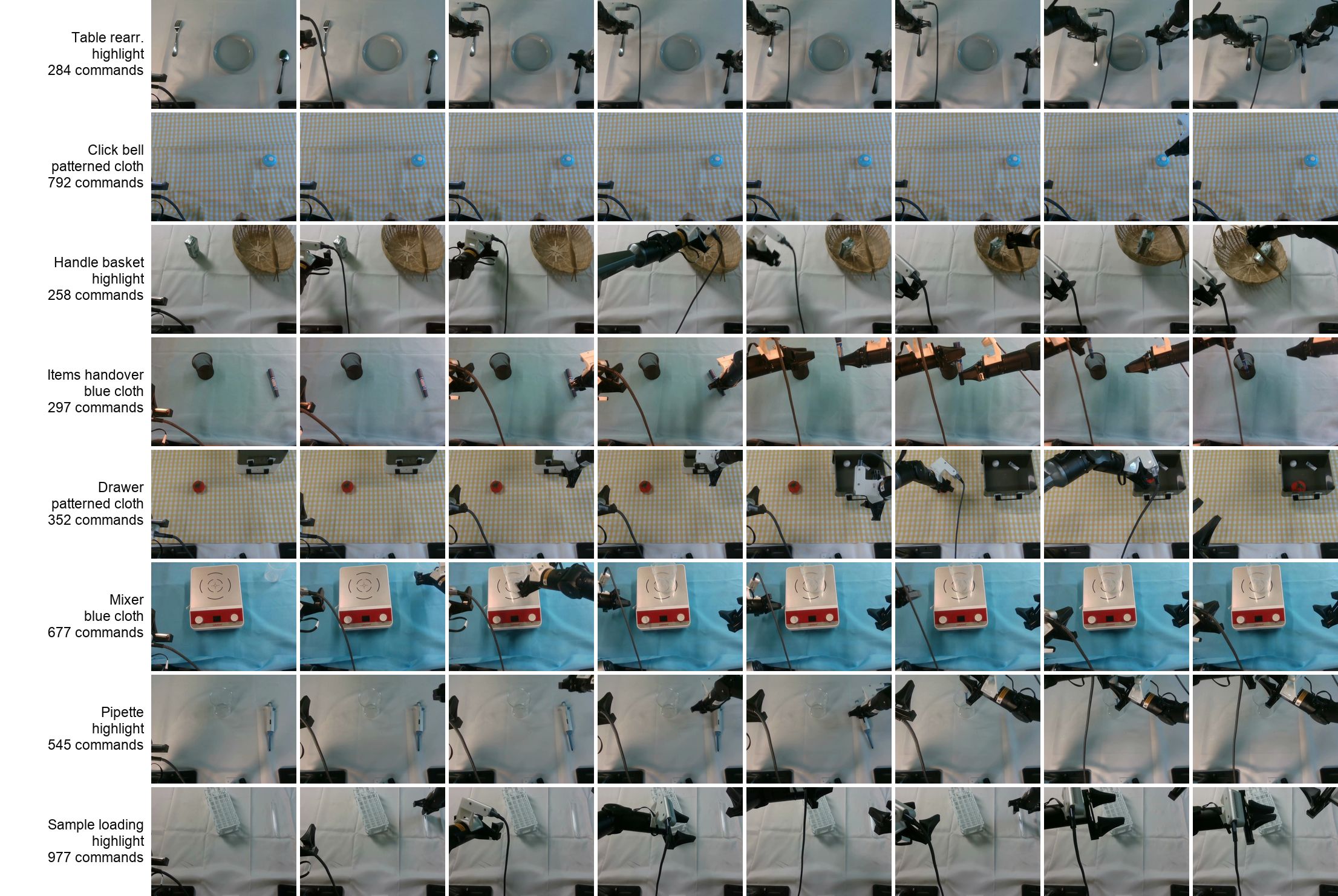}
\caption{Successful trials on the robot, eight head camera frames per trial spread evenly over the trial. For each task we show the success with the median number of commands. Water pouring and item assembly have no successful trial.}
\label{fig:app_success}
\end{figure}

\begin{figure}[p]
\centering
\includegraphics[width=\linewidth]{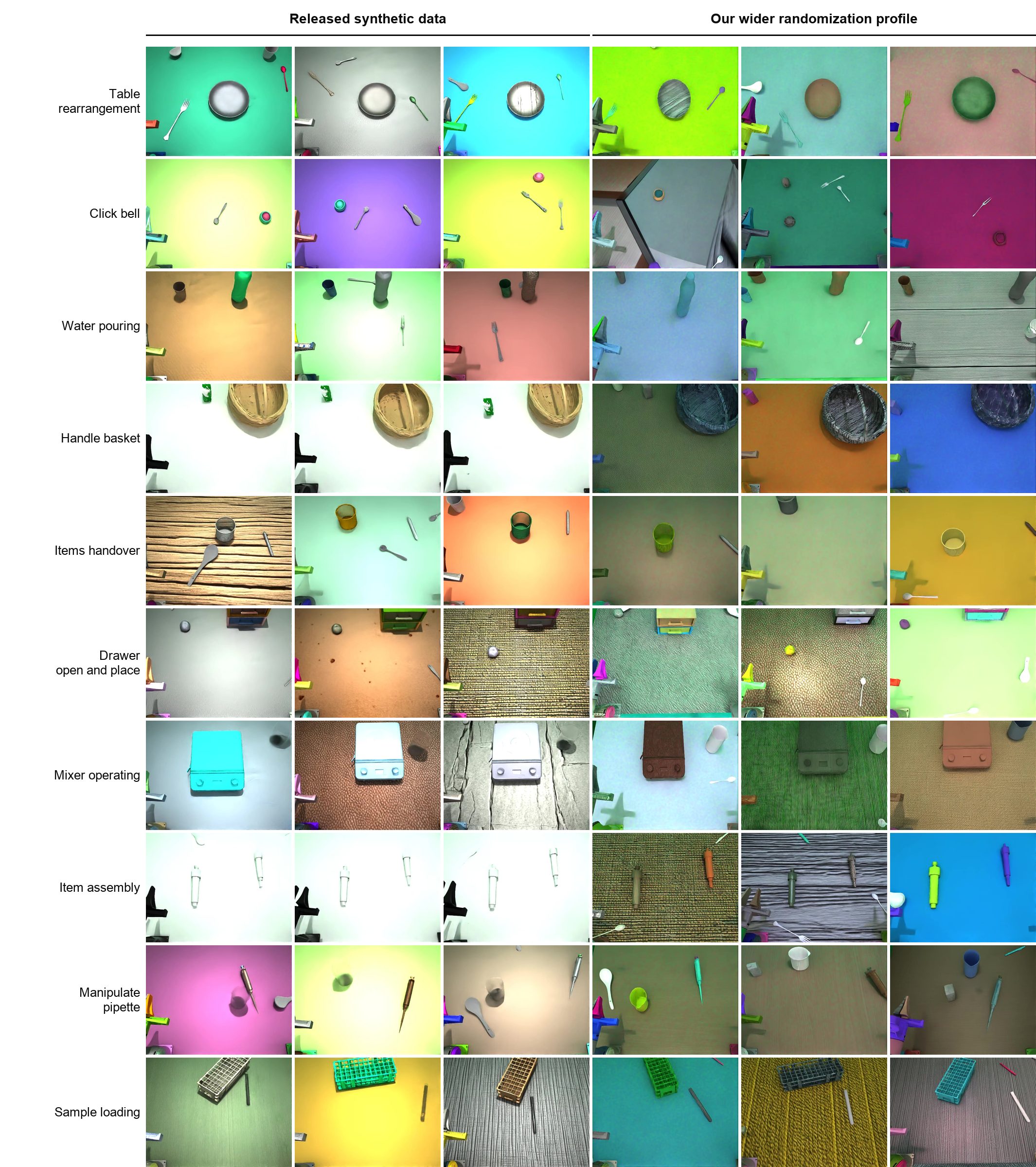}
\caption{First frames of scripted expert episodes in the training set. Left, three episodes of the released synthetic data per task. Right, three episodes collected with our wider randomization profile, which varies cloth textures, object colours and distractors more strongly.}
\label{fig:app_simscenes}
\end{figure}

\begin{figure}[p]
\centering
\includegraphics[width=\linewidth]{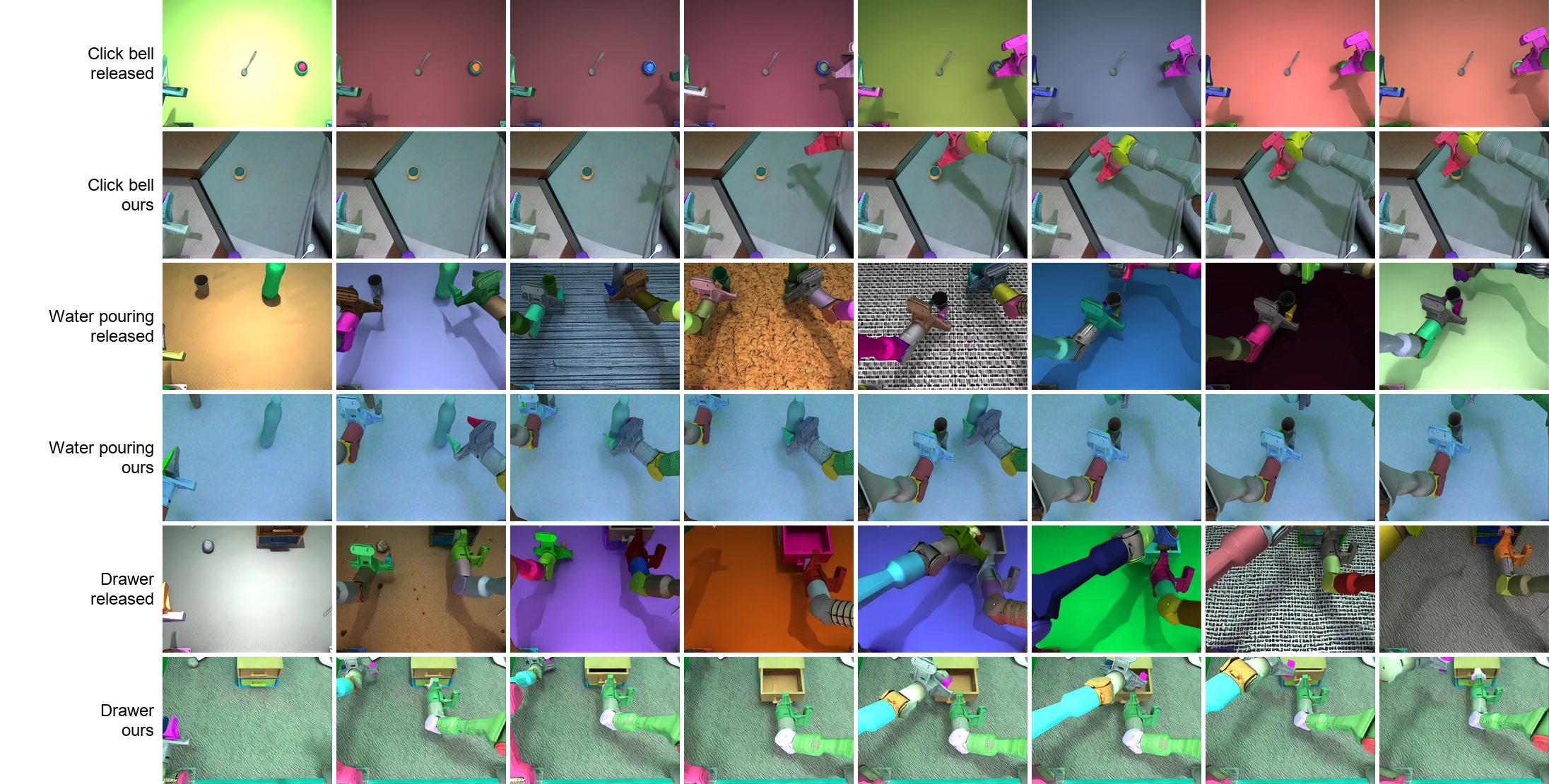}
\caption{Appearance within one episode, eight frames from start to end. In the released data lighting and materials are drawn again every ten steps. In our profile they are drawn once per episode, so the cloth and the objects keep their appearance as they do on the robot.}
\label{fig:app_simwithin}
\end{figure}

\begin{figure}[p]
\centering
\includegraphics[width=\linewidth]{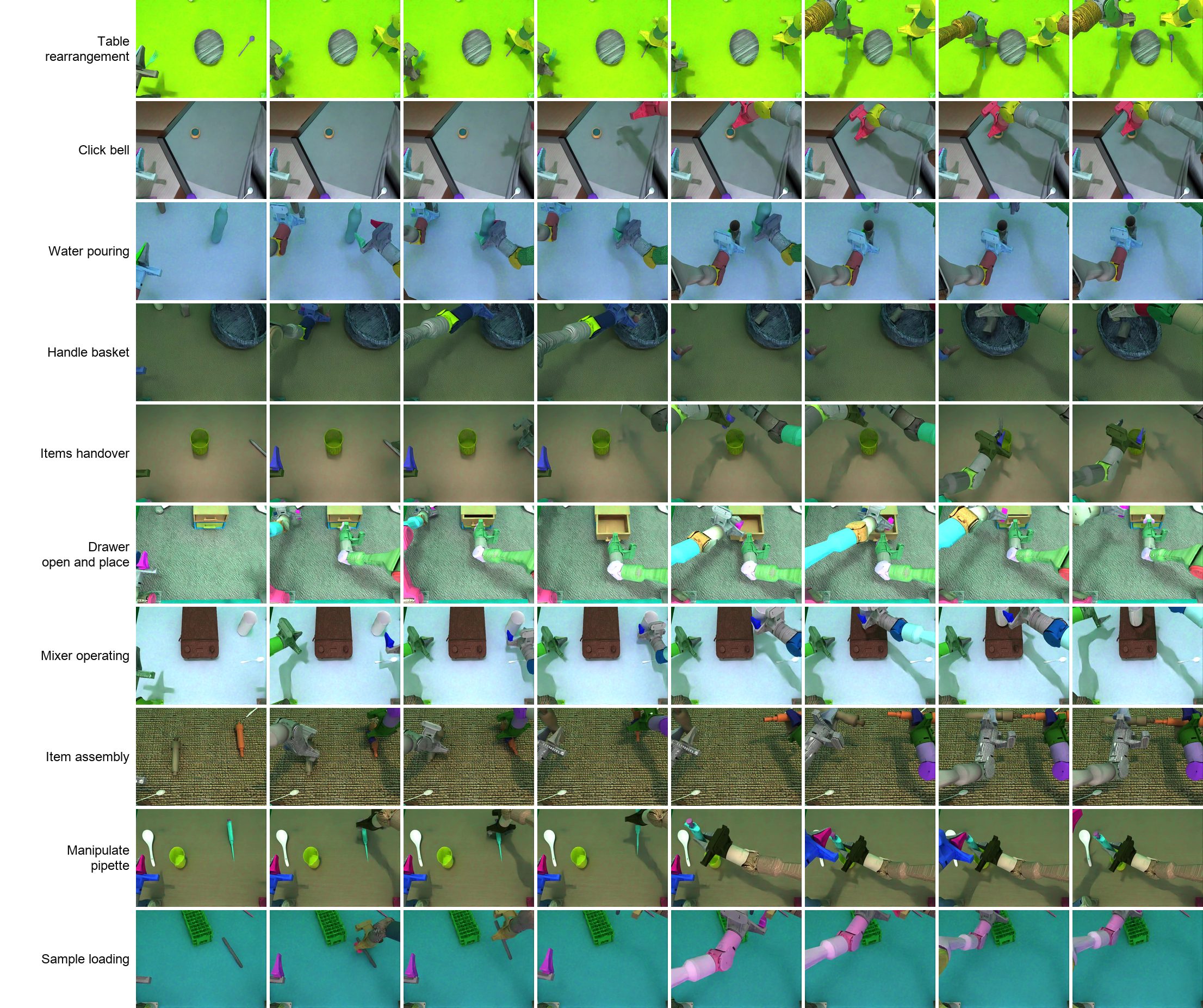}
\caption{Scripted expert episodes of our randomization profile for the ten tasks, eight head camera frames per episode.}
\label{fig:app_simrollouts}
\end{figure}

This appendix collects frames from the robot and from the simulator. Figure~\ref{fig:app_scenes} shows one robot scene per task and setting next to a released synthetic scene, and Figure~\ref{fig:app_views} shows the three camera views. Figure~\ref{fig:app_success} shows one successful trial for each of the eight tasks with a success. Figures~\ref{fig:app_simscenes} to~\ref{fig:app_simrollouts} illustrate the synthetic training data of Section~\ref{sec:method}, including the difference between the released data and our wider randomization profile.

\end{document}